\ifx\XeTeXversion\undefined\pdfoutput=1\fi
\documentclass[11pt]{article}

\usepackage[preprint]{acl}

\usepackage{times}
\usepackage{latexsym}
\usepackage[T1]{fontenc}
\usepackage[utf8]{inputenc}
\usepackage{microtype}
\usepackage{inconsolata}
\usepackage{graphicx}

\usepackage{amsmath}
\usepackage{amssymb}
\usepackage{booktabs}
\usepackage{multirow}
\usepackage{colortbl}
\usepackage{xcolor}
\usepackage{enumitem}
\usepackage{tikz}
\usetikzlibrary{positioning,arrows.meta,fit,backgrounds,calc,shapes.geometric}
\usepackage{pgfplots}
\pgfplotsset{compat=1.18}

\definecolor{ardBlue}{HTML}{2B5B84}
\definecolor{ardTeal}{HTML}{2A8C82}
\definecolor{ardAmber}{HTML}{D97724}
\definecolor{ardRed}{HTML}{B84A39}
\definecolor{ardGray}{HTML}{6B7280}
\definecolor{rowTint}{HTML}{F3F6FA}
\definecolor{rowBest}{HTML}{EAF3EE}

\setlist{nosep, leftmargin=1.15em}
\newcommand{\method}{\textsc{EvoDRL}}
\newcommand{\dl}{\mathcal{D}_L}
\newcommand{\du}{\mathcal{D}_U}
\newcommand{\pool}{\mathcal{E}}
\newcommand{\tstar}{T^\star}
\newcommand{\pp}{\ifmmode\,\text{pp}\else\,pp\fi}

\title{EvoDRL: Evolve, Distill, and Reinforce --- From Self-Evolving LLM Portfolios to Compact Students under Sparse Feedback}

\author{
  Junyi Bian$^{*,1,2}$ \quad
  Chenghao Yang$^{*,1}$ \quad
  Haipang Wu$^{1}$ \quad
  Qiang Wang$^{1}$ \quad
  Jitao Sang$^{\dagger,2}$ \\
  $^{1}$HiThink Research \\
  $^{2}$School of Computer Science and Technology, Beijing Jiaotong University \\
  \texttt{bianjunyi@fudan.edu.cn} \quad \texttt{\{yangchenghao, wuhaipang, wangqiang3\}@myhexin.com} \\
  \texttt{jtsang@bjtu.edu.cn}
}

\begin{document}
\maketitle
\begingroup
\renewcommand\thefootnote{}\footnote{$^{*}$Both authors contributed equally to this research. $^{\dagger}$Corresponding author.}
\addtocounter{footnote}{-1}
\endgroup

\setlength{\abovedisplayskip}{5pt plus 1pt minus 1pt}
\setlength{\belowdisplayskip}{5pt plus 1pt minus 1pt}
\setlength{\abovedisplayshortskip}{3pt plus 1pt minus 1pt}
\setlength{\belowdisplayshortskip}{3pt plus 1pt minus 1pt}

\begin{abstract}
Adapting large language models (LLMs) to contextual decision tasks such as recommendation faces two bottlenecks: scarce real user feedback ($\sim 1{,}000$ labeled instances) and high serving costs for frontier LLMs.
We present \textbf{\emph{Evolve--Distill--Reinforce} (\method{})}, a three-stage framework that compresses black-box LLM capabilities into a compact $0.8\text{B}$ student by reusing the same sparse feedback across evolution, distillation, and reinforcement learning.
In \textbf{Stage~1 (Evolve)}, sparse feedback drives a black-box LLM (\texttt{deepseek-v4.1-flash}) to evolve a deduplicated portfolio of $22$ strategy teachers that annotate $9{,}500$ unlabeled contexts ($\du$).
In \textbf{Stage~2 (Distill)}, we train a \texttt{Qwen3.5-0.8B} student on per-teacher hard pseudo-label streams rather than small-dev calibrated soft targets while isolating held-out gold labels from SFT.
In \textbf{Stage~3 (Reinforce)}, we apply few-shot RL on held-out gold feedback anchored by forward KL on $\du$ toward smoothed multi-teacher votes (optionally blended with unlabeled self-ensemble predictions).
Across $3$-seed evaluations on an 11-domain recommendation benchmark (\texttt{public6400}, disclosed as an exposed development set), single-model \texttt{Qwen3.5-0.8B} macro Hit@1 climbs from $21.1\%$ (base) and $32.8\%$ (gold SFT) to $38.47\%$ (1-teacher KD), $43.79\%$--$44.63\%$ (22-teacher KD), and \textbf{45.58\%--45.79\%} after Stage~3 RL, surpassing a zero-shot $27\text{B}$ base ($39.64\%$) with $34\times$ fewer parameters.
Over each model's own Stage~2 start, Stage~3 adds \textbf{+0.95\pp{}} via 18-step exact policy gradient and \textbf{+1.99\pp{}} via vote-and-self-ensemble GRPO, while ablations explain why naive SFT$\to$RL ($-2.46\pp$), unanchored GRPO ($-0.27\pp$), gold CE ($-0.16\pp$), and explicit routing ($-1.55\pp$) fail.
\end{abstract}

\section{Introduction}
\label{sec:intro}

Adapting large language models (LLMs) to high-throughput contextual decision tasks---such as personalized recommendation---confronts two coupled bottlenecks.
First, real user feedback is expensive and slow to collect, leaving newly launched scenarios with as few as $\sim 1{,}000$ labeled instances ($\dl$).
Second, serving frontier-scale LLMs online incurs prohibitive latency and compute cost, making compact student models ($\le 1\text{B}$ parameters) far more viable in production.

Autonomous LLM-driven algorithm discovery, or \emph{AutoResearch} \citep{wang2026selfevolving,chandran2026autoresearch,novikov2025alphaevolve}, sits squarely at this intersection: it uses a large LLM's reasoning priors to evolve prompts, rules, and decision procedures from sparse validation feedback, yet typically deploys a single heavyweight LLM winner.
Conversely, multi-teacher LLM distillation \citep{ma2026mopd,fang2026latentmopd,nvidia2026nemotron3} assumes white-box token logits or hidden states, abundant labels, or verifiable single-answer domains---conditions violated when teachers are black-box evolved prompt/program variants outputting conflicting discrete choices over unlabeled contexts.

We ask: \textbf{With only $\sim 1{,}000$ real-feedback samples and a black-box large LLM, can we evolve a multi-teacher portfolio, distill it into a compact $0.8\text{B}$ student via unlabeled annotation, and further improve the student through few-shot reinforcement learning?}

We introduce \textbf{\emph{Evolve--Distill--Reinforce} (\method{})}, illustrated in Figure~\ref{fig:ard-pipeline}.
Its central principle is to \emph{reuse the same scarce feedback budget $\dl$ across three coupled stages} bridged by a larger pool of unlabeled contexts $\du$ ($9{,}500$ instances), while strictly preventing SFT memorization from extinguishing Stage~3 RL gradients:
\begin{enumerate}
    \item \textbf{Stage 1 (Evolve: Self-Evolving Teacher Portfolio).} Sparse real feedback $\dl$ drives a black-box LLM AutoResearch loop (\texttt{deepseek-v4.1-flash}) to discover a deduplicated portfolio of $K{=}22$ strategy teachers $\pool=\{E_1,\dots,E_{22}\}$ with strong cross-context complementarity, which annotate all contexts in $\du$.
    \item \textbf{Stage 2 (Distill: Hard-Stream Multi-Teacher KD with Gold Isolation).} Rather than distilling small-dev calibrated soft targets, we train a compact \texttt{Qwen3.5-0.8B} student on the raw per-teacher hard pseudo-label stream ($208{,}944$ rows) while holding out either all $800$ gold labels (\emph{Pure-Pseudo SFT}) or a user-disjoint $400$-example gold subset (\emph{Split-Gold SFT}) for Stage~3.
    \item \textbf{Stage 3 (Reinforce: Teacher-Anchored Few-Shot RL).} On the held-out gold subset, we refine the distilled student via few-shot RL (18-step exact policy gradient or 37-step GRPO) regularized by forward KL on unlabeled $\du$ toward smoothed 22-teacher vote distributions (optionally blended with first-round unlabeled self-ensemble predictions).
\end{enumerate}

\begin{figure*}[t]
\centering
\resizebox{\textwidth}{!}{%
\begin{tikzpicture}[
    font=\sffamily\footnotesize,
    >=Stealth,
    node distance=0.35cm and 0.5cm,
    box/.style={draw, rounded corners=3pt, align=center, inner sep=5pt, line width=0.7pt},
    data/.style={box, fill=rowTint, draw=ardBlue!75, text width=6.6cm},
    stagebg/.style={draw, dashed, rounded corners=5pt, line width=0.8pt, inner sep=7pt},
    stepbox/.style={box, fill=white, text width=4.3cm, minimum height=1.18cm},
    arrow/.style={->, line width=0.85pt, draw=ardGray!90},
    darrow/.style={->, line width=0.85pt, dashed, draw=ardBlue!85}
]

\node[data] (dl) {\textbf{Sparse Real Feedback} $\dl$ ($\sim 1{,}000$ rows)\\[-1pt]\scriptsize $800$ fit ($\dl^{\text{fit}}$) + $200$ inner-dev ($\dl^{\text{dev}}$)};
\node[data, right=1.8cm of dl, fill=ardTeal!8, draw=ardTeal!80] (du) {\textbf{Unlabeled Context Pool} $\du$ ($9{,}500$ rows)\\[-1pt]\scriptsize Blind recommendation contexts (true labels sealed)};

\node[stepbox, draw=ardBlue, fill=ardBlue!7, below=1.55cm of dl.south west, anchor=north west, xshift=0.12cm] (s1a) {\textbf{Black-Box AutoResearch}\\[-1pt]\scriptsize \texttt{deepseek-v4.1-flash} search \& dedup};
\node[stepbox, draw=ardBlue, below=0.32cm of s1a] (s1b) {\textbf{22-Teacher Portfolio} $\pool$\\[-1pt]\scriptsize $\pool=\{E_1,\dots,E_{22}\}$ (dev Oracle $69.7\%$)};
\node[stepbox, draw=ardBlue!80, fill=rowTint, below=0.32cm of s1b] (s1c) {\textbf{Full-$\du$ Annotation}\\[-1pt]\scriptsize $208{,}944$ hard rows + smoothed votes $q_{\text{vote}}$};

\node[stepbox, draw=ardTeal, fill=ardTeal!8, right=0.82cm of s1a] (s2a) {\textbf{Hard-Stream Multi-Teacher SFT}\\[-1pt]\scriptsize Per-teacher hard pseudo-labels ($792$ steps)};
\node[stepbox, draw=ardTeal, below=0.32cm of s2a] (s2b) {\textbf{Gold Isolation (No RL Leakage)}\\[-1pt]\scriptsize \emph{Pure-Pseudo} ($0$ gold) or \emph{Split-Gold} ($400$ gold)};
\node[stepbox, draw=ardTeal!80, fill=rowBest, below=0.32cm of s2b] (s2c) {\textbf{Distilled 0.8B Checkpoint}\\[-1pt]\scriptsize \texttt{Qwen3.5-0.8B}: $43.79\%$ or $44.63\%$};

\node[stepbox, draw=ardAmber, fill=ardAmber!10, right=0.82cm of s2a] (s3a) {\textbf{Held-Out Gold RL Update}\\[-1pt]\scriptsize Exact PG ($400$, $18$ st.) or GRPO ($800$, $37$ st.)};
\node[stepbox, draw=ardAmber, below=0.32cm of s3a] (s3b) {\textbf{$\du$ Forward-KL Anchor ($\lambda{=}0.5$)}\\[-1pt]\scriptsize Smoothed votes $q_{\text{vote}}$ (+ optional self-ens.)};
\node[stepbox, draw=ardAmber!90, fill=ardAmber!16, below=0.32cm of s3b] (s3c) {\textbf{Final Compact 0.8B Student}\\[-1pt]\scriptsize \textbf{45.58\%} ($+0.95\pp$) / \textbf{45.79\%} ($+1.99\pp$)};

\begin{scope}[on background layer]
  \node[stagebg, draw=ardBlue!70, fill=ardBlue!3, fit=(s1a)(s1b)(s1c), inner ysep=10pt] (bg1) {};
  \node[stagebg, draw=ardTeal!75, fill=ardTeal!3, fit=(s2a)(s2b)(s2c), inner ysep=10pt] (bg2) {};
  \node[stagebg, draw=ardAmber!85, fill=ardAmber!4, fit=(s3a)(s3b)(s3c), inner ysep=10pt] (bg3) {};
\end{scope}

\node[fill=white, inner sep=2pt, font=\sffamily\bfseries\footnotesize, text=ardBlue] at (bg1.north) {Stage 1 --- Evolve};
\node[fill=white, inner sep=2pt, font=\sffamily\bfseries\footnotesize, text=ardTeal] at (bg2.north) {Stage 2 --- Distill};
\node[fill=white, inner sep=2pt, font=\sffamily\bfseries\footnotesize, text=ardAmber!90!black] at (bg3.north) {Stage 3 --- Reinforce};

\draw[arrow] (s1a) -- (s1b);
\draw[arrow] (s1b) -- (s1c);
\draw[arrow] (s2a) -- (s2b);
\draw[arrow] (s2b) -- (s2c);
\draw[arrow] (s3a) -- (s3b);
\draw[arrow] (s3b) -- (s3c);

\draw[arrow, draw=ardBlue!85] (s1c.east) -- ++(0.30,0) |- (s2a.west);
\draw[arrow, draw=ardTeal!85] (s2c.east) -- ++(0.30,0) |- (s3a.west);

\coordinate (dlBus) at ($(dl.south)+(0,-0.32)$);
\coordinate (duBus) at ($(du.south)+(0,-0.64)$);
\draw[darrow] (dl.south) -- (dlBus) -| ([xshift=-1.75cm]bg1.north);
\draw[darrow] (dlBus) -| ([xshift=-1.75cm]bg2.north);
\draw[darrow] (dlBus) -| ([xshift=-1.80cm]bg3.north);
\draw[->, line width=0.85pt, dashed, draw=ardTeal!85] (du.south) -- (duBus) -| ([xshift=1.75cm]bg1.north);
\draw[->, line width=0.85pt, dashed, draw=ardTeal!85] (duBus) -| ([xshift=1.80cm]bg3.north);

\end{tikzpicture}%
}
\caption{\textbf{Overview of the \emph{Evolve--Distill--Reinforce} (\method{}) pipeline.} The same scarce feedback budget $\dl$ ($800$ fit + $200$ dev) is reused across three stages without leaking RL labels into SFT: \textbf{Stage~1} evolves a deduplicated portfolio of $22$ black-box teachers on \texttt{deepseek-v4.1-flash} and annotates $9{,}500$ unlabeled contexts $\du$; \textbf{Stage~2} distills per-teacher hard pseudo-label streams into \texttt{Qwen3.5-0.8B} while reserving either all $800$ or a user-disjoint $400$ gold subset; \textbf{Stage~3} applies few-shot RL on the held-out gold feedback anchored by forward KL on $\du$ toward smoothed multi-teacher votes (and optionally first-round unlabeled self-ensemble predictions).}
\label{fig:ard-pipeline}
\end{figure*}

We investigate three research questions across $3$-seed experiments on an 11-domain recommendation benchmark (\texttt{public6400}, transparently disclosed as an exposed development evaluation benchmark in Section~\ref{sec:setup}):
\textbf{RQ1 (Stage 1$\to$2):} How much does a self-evolving multi-teacher portfolio gain over scarce gold SFT or single-teacher distillation, and do raw hard pseudo-label streams outperform small-dev calibrated soft targets on a compact $0.8\text{B}$ student?
\textbf{RQ2 (Stage 2$\to$3):} Why does standard SFT$\to$RL fail under sparse feedback, and how do gold isolation and unlabeled teacher-vote KL anchoring enable reliable post-distillation RL gains?
\textbf{RQ3 (Diagnostics):} Which intuitively appealing mechanisms---including explicit latent strategy routing with mutual-information regularization, small-dev checkpoint selection, and extended RL training---fail in the sparse-feedback $0.8\text{B}$ regime?

\paragraph{Contributions.}
We do not claim individual ingredients---evolutionary prompt search \citep{liu2026eohs}, multi-teacher on-policy distillation \citep{ma2026mopd}, or GRPO---as standalone novelties. Our contributions are:
\begin{enumerate}
    \item \textbf{End-to-End Sparse-Feedback Framework:} \method{}, a black-box three-stage pipeline (\emph{Evolve--Distill--Reinforce}) that lifts single-model \texttt{Qwen3.5-0.8B} macro Hit@1 on \texttt{public6400} from $21.1\%$ (base) and $32.8\%$ (gold-only SFT) to $38.47\%$ (1-teacher KD), $43.79\%$--$44.63\%$ (22-teacher KD), and \textbf{45.58\%--45.79\%} after Stage~3 RL---surpassing a zero-shot $27\text{B}$ base ($39.64\%$) with $34\times$ fewer parameters.
    \item \textbf{Controlled Stage 2$\to$3 RL Recipe:} We diagnose why naive SFT$\to$RL degrades accuracy by $-2.46\pp$ (gold memorization leaves near-zero group advantage) and show that isolating RL gold plus anchoring $\du$ to smoothed multi-teacher votes yields \textbf{+0.95\pp{}} ($[+0.43, +1.49]$) in a clean 18-step exact-PG single-round recipe and \textbf{+1.99\pp{}} ($[+1.33, +2.62]$) with two-round unlabeled self-ensemble mixing, whereas pure GRPO ($-0.27\pp$) and continued gold CE ($-0.16\pp$) both fail.
    \item \textbf{Actionable Negative Findings:} We document three high-signal negative results at $0.8\text{B}$ scale: (i)~hard multi-teacher streams beat small-dev calibrated soft targets by $+2.35\pp$ in SFT; (ii)~explicit latent strategy routing collapses to uniform zero-gradient fixed points ($-1.55\pp$); and (iii)~\texttt{dev200} step selection consistently underperforms fixed endpoints ($-0.45\pp$ to $-0.73\pp$).
\end{enumerate}

\section{Related Work}
\label{sec:related}

\method{} sits at the intersection of three literatures under a specific constraint combination: black-box evolved prompt/program teachers (no access to teacher logits), conflicting discrete outputs over unlabeled $\du$, and a single $\sim 1\text{k}$ labeled feedback budget shared across evolution, distillation, and RL.

\paragraph{AutoResearch and Evolutionary Teacher Portfolios.}
Autonomous LLM optimization loops have been applied to recommendation in dual-loop agents \citep{wang2026selfevolving}, production failure-mode studies \citep{chandran2026autoresearch}, Self-EvolveRec \citep{kim2026selfevolverec}, and RecHarness \citep{ling2026recharness}, alongside general code discovery in AlphaEvolve \citep{novikov2025alphaevolve} and GEAR \citep{jeddi2026gear}---all targeting a single heavyweight incumbent.
Portfolio methods---GEPA \citep{agrawal2026gepa}, EoH-S \citep{liu2026eohs}, MOSAIC \citep{gungordu2026mosaic}, C-Evolve \citep{li2026cevolve}, and Mixture-of-Prompts \citep{wang2024mop}---optimize cross-instance complementarity, echoing ensemble diversity theory \citep{wood2023diversity,allenzhu2023ensemble}, yet still require querying large models at test time.
On small-sample validity, adaptive holdout reuse \citep{dwork2015reusable}, Hidden Consistent Evaluation in AIRA\_2 \citep{hambardzumyan2026aira2}, and description-length bounds \citep{bertran2026whatfits} highlight validation overfitting risks---a phenomenon we observe directly when \texttt{dev200}-calibrated weights and \texttt{dev200} early stopping underperform simpler uniform-vote and fixed-step alternatives on \texttt{public6400}.

\paragraph{Multi-Teacher and On-Policy Distillation.}
Multi-Teacher On-Policy Distillation (MOPD) \citep{xiaomi2026mimo,ma2026mopd,nvidia2026nemotron3}, Latent-MOPD \citep{fang2026latentmopd}, and ExOPD \citep{yang2026exopd} build on GKD \citep{agarwal2024gkd}, MiniLLM \citep{gu2024minillm}, and Qwen3 \citep{qwen2025qwen3} to integrate multiple specialists.
When teachers disagree, Knowledge Purification \citep{jin2026purification}, TGOPD \citep{zhang2026tgopd}, MT-SDPO \citep{he2026mtsdpo}, and TrustMOPD \citep{sun2026trustmopd} add reliability gating, but require white-box token logits or hidden states.
Black-box distillation methods (GAD, \citealp{ye2025gad}; PU-RL, \citealp{kou2026purl}; SCoRe, \citealp{lyu2026score}) remain single-teacher.
In recommendation, Three Minds One Student \citep{xu2026threeminds} and EKD4Rec \citep{wang2025ekd4rec} aggregate teachers without post-distillation RL, while DLLM2Rec \citep{cui2024dllm2rec} and Rank-GRPO \citep{zhu2026rankgrpo} rely on a single teacher or substantially larger label budgets.
Our Stage~2 and Stage~3 results bridge this gap by showing that hard per-teacher streams excel during SFT, whereas smoothed multi-teacher vote distributions serve as an effective forward-KL anchor during on-policy RL.

\paragraph{Few-Shot RL, Self-Distillation, and Explicit Routing.}
Combining sparse verifiable rewards with dense distillation anchors has been explored in single-teacher settings \citep{xu2026beyondgrpo,prabhakar2026opdgrpo,lin2025recr1,wang2025oneexample}, while \citet{yi2026collapse} caution that repeated verifier-filtered self-labeling can collapse onto verifier bias.
A parallel line explores explicit discrete mode routing via SFT+RL \citep{fang2025thinkless,wu2025arm,lu2024zooter,peng2026padd,li2026structuringmoe} and diagnoses routing collapse in GRPO and LoRA mixtures \citep{molavi2026select,qiu2026remix,ma2026rogrpo,ma2026r3}.
Consistent with these collapse warnings, our controlled 3-seed evaluation shows that explicit tag routing with mutual-information regularization fails to break uniform symmetry on a $0.8\text{B}$ student under sparse feedback, whereas implicit multi-teacher integration via hard-stream SFT plus vote-anchored RL succeeds reliably.

\section{Problem Formulation}
\label{sec:formulation}

\paragraph{Task and Sparse-Feedback Setting.}
We study offline contextual recommendation formulated as $C$-way next-behavior choice ($C{=}5$ candidates per user context $x$).
A newly launched scenario provides a scarce labeled feedback set $\dl = \{(x_j, y_j)\}_{j=1}^{N_L}$ ($N_L{=}1{,}000$), partitioned into a training fit split $\dl^{\text{fit}}$ ($800$ rows) and an inner development split $\dl^{\text{dev}}$ ($200$ rows), alongside a larger pool of unlabeled user contexts $\du = \{x_j\}_{j=1}^{N_U}$ ($N_U{=}9{,}500$) whose ground-truth choices are unobserved.
We assume black-box access to a frozen large LLM (returning sampled text outputs only, without token logits) and aim to produce a single deployable compact student $S_\theta$ (\texttt{Qwen3.5-0.8B}) maximizing 11-domain macro Hit@1 accuracy $U(S_\theta)$.

\paragraph{Three-Stage Capability Transfer.}
Given a portfolio of $K$ evolved black-box teachers $\pool = \{E_1, \dots, E_K\}$ discovered on $\dl$, let $u_k(x) \in \{0,1\}$ denote whether teacher $E_k$ selects the true choice on context $x$.
The portfolio's single-best accuracy and per-instance Oracle ceiling are:
\begin{align}
    \mathrm{Best} &= \max_{k \in [K]} \mathbb{E}_x[u_k(x)], \nonumber \\
    \mathrm{Oracle} &= \mathbb{E}_x\!\Big[\max_{k \in [K]} u_k(x)\Big],
    \label{eq:headroom}
\end{align}
with Oracle headroom $H = \mathrm{Oracle} - \mathrm{Best} \ge 0$.
In \method{}, student performance builds across three verifiable transitions:
\begin{align}
    U(S_{\text{final}})
    &= U(S_0)
    + \underbrace{\big[U(S_{\text{KD}}) - U(S_0)\big]}_{\Delta_{\text{Stage 2 (Distill)}}} \nonumber \\
    &\quad + \underbrace{\big[U(S_{\text{RL}}) - U(S_{\text{KD}})\big]}_{\Delta_{\text{Stage 3 (Reinforce)}}},
    \label{eq:stage-decomp}
\end{align}
where $S_0$ is the untrained compact base, $S_{\text{KD}}$ is the student distilled from $\pool$ on $\du$ (plus any non-RL gold subset), and $S_{\text{RL}}$ is the student after Stage~3 RL initialized strictly from $S_{\text{KD}}$.
Evaluating $\Delta_{\text{Stage 3}}$ against each model's \emph{own} Stage~2 checkpoint $S_{\text{KD}}$ isolates whether RL genuinely improves over its starting point, while comparing $U(S_{\text{RL}})$ against the strongest non-RL distillation baseline establishes whether the full three-stage pipeline achieves the highest final accuracy.

\paragraph{Small-Sample Variance and Feedback Regime.}
With $N_L{=}1{,}000$, a $200$-example inner validation set $\dl^{\text{dev}}$ carries a single-model standard error of $\approx 3.5\pp$ (each instance shifts accuracy by $0.5\pp$), making small-dev checkpoint selection and aggressive dev-based teacher reweighting vulnerable to overfitting \citep{hambardzumyan2026aira2}.
Because our offline benchmark provides verifiable ground-truth target choices $y \in \{1,\dots,5\}$ on $\dl^{\text{fit}}$, Stage~3 RL uses exact binary rewards $r(x,a) = \mathbb{I}[a = y]$ \citep{lin2025recr1,wang2025oneexample}, avoiding learned reward-model bias while requiring careful control against overfitting $800$ gold examples.

\section{The \method{} Framework}
\label{sec:method}

\method{} (\emph{Evolve--Distill--Reinforce}) couples black-box evolutionary search, hard-stream multi-teacher distillation, and unlabeled-anchored few-shot RL across three stages.

\subsection{Stage 1: Self-Evolving Teacher Portfolio}
\label{sec:stage1}

Using $\dl = \dl^{\text{fit}} \cup \dl^{\text{dev}}$, an outer AutoResearch loop evolves black-box decision programs (system prompts, user-history templates, example-selection rules, and pre-answer guidance) executed by a frozen large LLM (\texttt{deepseek-v4.1-flash}).
Rather than retaining only a single winner, we collect all distinct evolved programs discovered across search rounds, screening runs, and seeds, deduplicated strictly by normalized program hash \citep{liu2026eohs}.
This yields a portfolio $\pool = \{E_1, \dots, E_K\}$ ($K{=}22$ in recommendation, including the unmodified baseline $P_0$ and the strongest evolved teacher $\tstar$).

\paragraph{Unlabeled Annotation Protocol.}
Three operational safeguards proved essential for clean multi-teacher supervision on $\du$:
(1)~\emph{Hash deduplication}, preventing identical $P_0$ aliases from inflating teacher count;
(2)~\emph{Uniform full-$\du$ annotation}, where every frozen teacher in $\pool$ labels all $9{,}500$ contexts in $\du$ without held-out test gating; and
(3)~\emph{Truncation-consistent retry}, applying a single $16{,}384$-token retry whenever a $4{,}096$-token rollout truncates.
This produces two complementary representations of $\du$:
\begin{itemize}
    \item \textbf{Per-teacher hard stream} ($\mathcal{D}_U^{\text{hard}}$): $208{,}944$ valid $(x, \hat{y}_k)$ pairs expanding all $22$ teachers across $9{,}500$ contexts;
    \item \textbf{Per-context vote counts} ($v(x) \in \mathbb{Z}_{\ge 0}^{5}$): the number of teachers in $\pool$ selecting each candidate $c \in \{1,\dots,5\}$, alongside dev-calibrated soft targets $q_{\text{calib}}(\cdot \mid x)$ for ablation.
\end{itemize}

\subsection{Stage 2: Hard-Stream Distillation with Gold Isolation}
\label{sec:stage2}

We train a compact student $S_\theta$ (\texttt{Qwen3.5-0.8B-Base}) in answer-only mode, supervising only the choice digit ($1$--$5$) and end-of-turn token with random candidate-order permutations each epoch.

\paragraph{Why Hard Streams Beat Small-Dev Soft Targets in SFT.}
On compact $0.8\text{B}$ models, distilling directly from the flattened per-teacher hard stream $\mathcal{D}_U^{\text{hard}}$ via standard cross-entropy consistently outperforms distilling from \texttt{dev200}-calibrated soft distributions $q_{\text{calib}}$ (Section~\ref{sec:results}).
Intuitively, weighting $22$ teachers using only $200$ validation examples overfits \texttt{dev200}, whereas training directly on all per-teacher hard rows preserves full multi-teacher diversity across $9{,}500$ contexts without dev-weight distortion.

\paragraph{Gold Isolation for Downstream RL.}
A central finding of our study is that mixing all $800$ gold rows $\dl^{\text{fit}}$ into Stage~2 SFT causes the student to memorize them before RL starts (first-step RL reward reaches $0.87$--$0.94$), leaving near-zero within-group advantage and causing subsequent RL to \emph{degrade} accuracy.
We therefore enforce strict \textbf{gold isolation} between Stage~2 and Stage~3 via two designs:
\begin{enumerate}
    \item \textbf{Pure-Pseudo SFT (Reserve-All-Gold):} Stage~2 trains exclusively on $\mathcal{D}_U^{\text{hard}}$ ($16$ pseudo-label rows/step, $792$ steps, $0$ gold rows), reserving all $800$ gold rows $\dl^{\text{rl}} = \dl^{\text{fit}}$ for Stage~3.
    \item \textbf{Split-Gold SFT (User-Disjoint 400/400 Split):} We partition $\dl^{\text{fit}}$ by domain quota and \emph{whole user} into disjoint halves: $\dl^{\text{sft}}$ ($400$ rows, $260$ users) mixed with $\mathcal{D}_U^{\text{hard}}$ during Stage~2 ($4$ gold + $12$ pseudo-label rows/step, $792$ steps), and $\dl^{\text{rl}}$ ($400$ rows, $243$ users, $0$ overlapping users) held unseen for Stage~3.
\end{enumerate}

\subsection{Stage 3: Teacher-Anchored Few-Shot RL}
\label{sec:stage3}

Initialized from a gold-isolated Stage~2 checkpoint $\pi_{\text{KD}}$, Stage~3 optimizes the student on held-out gold feedback $\dl^{\text{rl}}$ using exact binary match reward $r(x,a) = \mathbb{I}[a=y]$ while anchoring the student's predictive distribution on unlabeled $\du$ via forward KL divergence:
\begin{align}
    \mathcal{L}_{\text{Stage3}}(\theta)
    &= \mathcal{L}_{\text{RL}}\big(\theta;\, \dl^{\text{rl}}\big) \nonumber \\
    &\quad + \lambda\, \mathbb{E}_{x \sim \du}\!\Big[
        D_{\text{KL}}\!\big(q_{\du}(\cdot \mid x)\,\|\,\pi_\theta(\cdot \mid x)\big)
    \Big],
    \label{eq:stage3-obj}
\end{align}
where $\lambda{=}0.5$ balances sparse gold reward optimization against dense unlabeled regularization ($64$ unlabeled rows per RL step).

\paragraph{Smoothed Multi-Teacher Vote Anchor.}
Rather than anchoring $\du$ to \texttt{dev200}-calibrated teacher weights, we construct a simple Laplace-smoothed vote distribution from the $22$-teacher portfolio:
\begin{equation}
    q_{\text{vote}}(c \mid x)
    = \frac{v_c(x) + \alpha}{\sum_{c'=1}^{C} v_{c'}(x) + C\alpha},
    \label{eq:smoothed-votes}
\end{equation}
with Laplace smoothing $\alpha{=}0.5$ and $C{=}5$ candidates.
Smoothing prevents zero-probability collapse when teachers disagree while eliminating \texttt{dev200} reweighting overfitting.

\paragraph{Two Concrete Instantiations.}
Equation~\eqref{eq:stage3-obj} yields two strong single-model recipes:
\begin{itemize}
    \item \textbf{Split-Gold + Exact-PG + Vote-KL (Primary Single-Round Recipe):} Starting from Split-Gold SFT, we optimize over the $400$ held-out gold rows ($3$ candidate permutations, $18$ steps) using \textbf{exact policy gradient} over the $C{=}5$ discrete choices---computing the analytical expected reward gradient and exact reference KL without action-sampling variance---coupled with $q_{\du} = q_{\text{vote}}$ ($\lambda{=}0.5$).
    \item \textbf{Pure-Pseudo + GRPO + Self-Ens/Vote-KL (Two-Round Self-Distilled Recipe):} Starting from Pure-Pseudo SFT, we run $37$-step GRPO ($n{=}8$ rollouts) on all $800$ held-out gold rows. To further refine the unlabeled anchor without touching any test data, we blend $q_{\text{vote}}$ equally with the average blind $\du$ predictions of three first-round anchored RL models:
    \begin{equation}
        q_{\text{mix}}(\cdot \mid x)
        = 0.5\,q_{\text{vote}}(\cdot \mid x)
        + 0.5\,\bar{\pi}_{\text{RL1}}(\cdot \mid x).
        \label{eq:selfens-mix}
    \end{equation}
\end{itemize}
We also evaluate single-round Pure-Pseudo + GRPO + Vote-KL ($q_{\du} = q_{\text{vote}}$, no self-ensemble) and systematically ablate gold placement, KL weight $\lambda$, anchor target, RL step budget, and explicit latent routing in Section~\ref{sec:results}.

\section{Experimental Setup}
\label{sec:setup}

\paragraph{Benchmark, Splits, and Data Bundles.}
Our end-to-end evaluation centers on an 11-domain offline recommendation benchmark framed as $5$-candidate next-behavior choice (macro Hit@1 across the 11 domains).
Table~\ref{tab:data-splits} summarizes every dataset split and training bundle used across Stages~1--3 and evaluation.
In Stage~1, all $22$ deduplicated teachers evolved on \texttt{deepseek-v4.1-flash} annotate the same $9{,}500$ blind unlabeled contexts $\du$ (with true labels permanently sealed), generating both a flattened $208{,}944$-row hard pseudo-label stream (\texttt{rec-v2-all-n22}) and per-context vote counts / calibrated soft targets (\texttt{rec-v2-soft-n22}).
For Split-Gold SFT and Exact-PG RL, $\dl^{\text{fit}}$ ($800$ rows) is partitioned once (fixed split seed~$0$) by domain quota and \emph{whole user} into mutually exclusive halves: $400$ SFT rows ($260$ users) and $400$ RL rows ($243$ users, $0$ overlapping users).

\begin{table*}[t]
\centering
\scriptsize
\setlength{\tabcolsep}{4pt}
\begin{tabular}{@{}p{1.2cm}p{2.7cm}p{4.3cm}p{6.8cm}@{}}
\toprule
\textbf{Stage} & \textbf{Split / Bundle} & \textbf{Size \& Composition} & \textbf{Role \& Isolation Boundary} \\
\midrule
Stage~1 & \texttt{fit800} + \texttt{dev200} & $800$ train + $200$ inner-dev gold (11 domains) & Drives black-box evolution (\texttt{deepseek-v4.1-flash}) to $K{=}22$ deduplicated teachers. \\
Stage~1$\to$2 & $\du$ (\texttt{pseudo9500}) & $9{,}500$ unlabeled contexts (answers sealed) & Annotated by all $22$ frozen teachers ($209{,}000$ raw calls; $4\text{k}\to 16\text{k}$ retry). \\
Stage~2 & \texttt{rec-v2-all-n22} & $208{,}944$ per-teacher hard rows + \texttt{fit800} & Trains \emph{Pure-Pseudo} ($0$ gold), \emph{All-Gold} ($800$ gold), and \emph{Split-Gold} ($400$ gold) SFT. \\
Stage~2 & \texttt{rec-v1} & $9{,}250$ valid rows from $\tstar$ + \texttt{fit800} & Single-teacher KD baselines (\emph{1-Teacher Pure-Pseudo} and \emph{1-Teacher Mixed}). \\
Stage~2 / 3 & \texttt{rec-v2-soft-n22} & $9{,}500$ $\du$ vote counts \& calib.\ soft targets & Stage~2 soft-KD ablation; Stage~3 $\du$ forward-KL anchor ($q_{\text{vote}}$ or $q_{\text{calib}}$). \\
Stage~2 / 3 & User-Disjoint Split & $\dl^{\text{sft}}$: $400$ ($260$ users); $\dl^{\text{rl}}$: $400$ ($243$ users) & Zero user overlap across halves; prevents SFT gold memorization before RL. \\
Stage~3 & \texttt{self\_ensemble\_bundle} & $9{,}500$ blind $\du$ mixed soft targets & $0.5\,q_{\text{vote}} + 0.5\,\bar{\pi}_{\text{RL1}}$ over $\du$ only; never accesses \texttt{public6400}. \\
Evaluation & \texttt{public6400} & $6{,}400$ rows ($6{,}271$ user-dedup rows) & Exposed development benchmark (see disclosure below); 11-domain macro Hit@1. \\
\bottomrule
\end{tabular}
\caption{\textbf{Summary of datasets, splits, and supervision bundles across Stages~1--3 and evaluation.}}
\label{tab:data-splits}
\end{table*}

\paragraph{Student Architecture and Training Details.}
All Stage~2 and Stage~3 students initialize from \texttt{Qwen/Qwen3.5-0.8B-Base} and are trained across three random seeds ($\text{seed}\in\{0,1,2\}$) in answer-only mode (supervising only the choice digit \texttt{1}--\texttt{5} and \texttt{<|im\_end|>}, with random candidate permutations each epoch).
Stage~2 SFT runs full-parameter AdamW (bf16 autocast, fp32 master weights, batch size $16$, cosine schedule, lr $10^{-5}$, $792$ steps): Pure-Pseudo SFT draws $16$ pseudo-label rows/step, while All-Gold and Split-Gold SFT mix $4$ gold + $12$ pseudo-label rows/step with equal stream weighting.
Stage~3 RL uses lr $2\times 10^{-6}$, prompt batch size $64$, mini-batch size $16$, reference KL coefficient $10^{-3}$, and $\du$ forward-KL weight $\lambda{=}0.5$ ($64$ unlabeled $\du$ rows/step):
\begin{itemize}
    \item \emph{Split-Gold Exact-PG + Vote-KL}: $400$ held-out gold rows $\times 3$ candidate orders ($1{,}200$ inputs, $18$ steps), exact $5$-choice policy gradient (unnormalized), $q_{\du}=q_{\text{vote}}$.
    \item \emph{Pure-Pseudo GRPO + Vote/Self-Ens KL}: $800$ held-out gold rows $\times 3$ copies ($37$ steps), GRPO ($n{=}8$ rollouts), $q_{\du}=q_{\text{vote}}$ or $q_{\text{mix}}$.
\end{itemize}
Inference evaluates $\arg\max$ over the five digit logits under the original candidate order using the frozen $P_0$ system prompt.

\paragraph{Evaluation Protocol and Transparent Disclosure.}
Because the inner development split (\texttt{dev200}, $200$ rows) is too small for reliable model selection and exhibits severe candidate-structure shortcuts (Section~\ref{sec:diagnostics}), we use \texttt{public6400} ($6{,}400$ rows across 11 domains) as an \textbf{exposed development evaluation benchmark} throughout Stage~2--3 configuration selection.
Crucially, \texttt{public6400} inputs and labels never enter training or self-ensemble target construction, no instance-level test feedback is inspected during iteration, and removing all $129$ rows whose users overlap with training (\texttt{dedup}, $6{,}271$ rows) changes all macro accuracies by $\le 0.1\pp$.
Following the main selection rule, we report \textbf{single-model 3-seed means $\pm$ sample SDs} at fixed training endpoints under the original candidate order.
All Stage~3 gains ($\Delta$) are computed strictly against each model's \emph{own} Stage~2 starting checkpoint using unrounded scores; paired 95\% confidence intervals use $10{,}000$ within-domain user-cluster bootstrap resamples after averaging matched seeds, conditioned on the observed seeds and without multiple-comparison correction.

\section{Empirical Results and Analysis}
\label{sec:results}

\begin{figure*}[t]
\centering
\begin{minipage}[t]{0.49\textwidth}
\centering
\begin{tikzpicture}
\begin{axis}[
    ybar,
    bar width=11pt,
    bar shift=0pt,
    width=\linewidth,
    height=4.9cm,
    ymin=15, ymax=51,
    xmin=-0.6, xmax=7.6,
    ylabel={Single-Model Macro Hit@1 (\%)},
    ylabel style={font=\footnotesize, yshift=-3pt},
    ytick={20,25,30,35,40,45,50},
    ymajorgrids=true,
    grid style={dashed, gray!30},
    xtick={0,1,2,3,4,5,6,7},
    xticklabels={Base, Gold, 1-Tch, 22-Soft, Pure-P, Split-S, Split-RL, Self-RL},
    xticklabel style={font=\scriptsize, rotate=28, anchor=east},
    tick label style={font=\scriptsize},
    axis lines*=left,
    nodes near coords,
    nodes near coords style={font=\tiny, yshift=1pt},
    every node near coord/.append style={/pgf/number format/fixed, /pgf/number format/precision=1}
]
\addplot[fill=ardGray!55, draw=ardGray] coordinates {(0, 21.1) (1, 32.8)};
\addplot[fill=ardBlue!65, draw=ardBlue] coordinates {(2, 38.5) (3, 41.4)};
\addplot[fill=ardTeal!80, draw=ardTeal] coordinates {(4, 43.8) (5, 44.6)};
\addplot[fill=ardAmber!85, draw=ardAmber!90!black] coordinates {(6, 45.6) (7, 45.8)};
\draw[dashed, ardRed, line width=0.75pt] (axis cs:-0.5,39.64) -- (axis cs:7.5,39.64);
\node[font=\tiny, text=ardRed, fill=white, inner sep=1pt, anchor=south west] at (axis cs:-0.45,42.5) {27B Base (39.6\%)};
\draw[->, ardRed, line width=0.5pt] (axis cs:0.6,42.4) -- (axis cs:0.6,39.8);
\end{axis}
\end{tikzpicture}\\[-2pt]
{\footnotesize (a) End-to-end 3-stage progression (\texttt{Qwen3.5-0.8B})}
\end{minipage}%
\hfill
\begin{minipage}[t]{0.49\textwidth}
\centering
\begin{tikzpicture}
\begin{axis}[
    xbar,
    bar width=7.5pt,
    bar shift=0pt,
    width=\linewidth,
    height=4.9cm,
    xmin=-3.25, xmax=2.85,
    ymin=-0.6, ymax=8.6,
    xlabel={Paired $\Delta$ Macro vs.\ Own Stage 2 Start (pp)},
    xlabel style={font=\footnotesize, yshift=2pt},
    xtick={-3,-2,-1,0,1,2},
    xmajorgrids=true,
    grid style={dashed, gray!30},
    ytick={0,1,2,3,4,5,6,7,8},
    yticklabels={All-Gold RL, Routed RL, Soft-KD RL, Pure GRPO, Gold CE, Calib-KL RL, Split-Exact RL, Vote-KL RL, Self-Dist. RL},
    tick label style={font=\scriptsize},
    axis lines*=left,
    nodes near coords,
    every node near coord/.append style={/pgf/number format/fixed, /pgf/number format/precision=2}
]
\addplot[fill=ardRed!75, draw=ardRed, nodes near coords style={font=\tiny, anchor=east, xshift=-1pt}] coordinates {
    (-2.46,0) (-1.55,1) (-0.86,2) (-0.27,3) (-0.16,4)
};
\addplot[fill=ardTeal!85, draw=ardTeal, nodes near coords style={font=\tiny, anchor=west, xshift=1pt}] coordinates {
    (0.63,5) (0.95,6) (1.58,7) (1.99,8)
};
\draw[black!75, line width=0.6pt] (axis cs:0,-0.6) -- (axis cs:0,8.6);
\end{axis}
\end{tikzpicture}\\[-2pt]
{\footnotesize (b) Stage 3 mechanism ablations ($\Delta$ vs.\ own Stage 2 start)}
\end{minipage}
\caption{\textbf{End-to-end 3-stage scaling and Stage~3 mechanism ablations on \texttt{public6400} (3-seed single-model macro Hit@1).} \textbf{(a)}~Moving from a single evolved teacher (\texttt{1-Tch}, $38.5\%$) to hard-stream 22-teacher distillation (\texttt{Pure-P} $43.8\%$, \texttt{Split-S} $44.6\%$) delivers the largest jump, surpassing the zero-shot 27B base ($39.6\%$); Stage~3 RL pushes single-model accuracy further to $45.6\%$ (\texttt{Split-RL}) and $45.8\%$ (\texttt{Self-RL}). \textbf{(b)}~Every Stage~3 bar compares strictly against its own Stage~2 starting model: memorizing gold in SFT (\texttt{All-Gold RL}, $-2.46\pp$), explicit routing (\texttt{Routed RL}, $-1.55\pp$), dropping $\du$ KL (\texttt{Pure GRPO}, $-0.27\pp$), or replacing RL with continued gold CE ($-0.16\pp$) all fail, whereas held-out gold RL with smoothed-vote $\du$ KL yields $+0.95\pp$ to $+1.99\pp$.}
\label{fig:empirical}
\end{figure*}

We report completed $3$-seed single-model macro Hit@1 results across Stages~1--3 alongside controlled ablations and negative findings.

\subsection{Stage 1: Self-Evolving Teacher Portfolio}
\label{sec:res-stage1}

In Stage~1 recommendation evolution on \texttt{deepseek-v4.1-flash}, four search rounds over \texttt{fit800}/\texttt{dev200} produced a verified champion teacher $\tstar$ (example-search \texttt{seed400}, hash \texttt{7f7dddbbc3fe0dd4}) reaching \textbf{47.97\%} macro Hit@1 on \texttt{dev200} versus $37.19\%$ for same-run unmodified $P_0$ (\textbf{+10.78\pp{}}, 95\% CI $[+6.25, +15.35]\pp$).
Collecting all distinct programs discovered across screening and deep-search trials and deduplicating by normalized program hash yields a $K{=}22$ teacher portfolio $\pool$ with large complementarity on \texttt{dev200}: cross-fitted best single teacher accuracy is $45.7\%$, dev-calibrated fusion reaches $46.7\%$, and per-instance Oracle accuracy reaches \textbf{69.7\%} ($H{=}+24.0\pp$ headroom).
Adding a single $16{,}384$-token retry for $4{,}096$-token truncations enabled uniform annotation of all $9{,}500$ contexts in $\du$, producing $208{,}944$ valid per-teacher hard labels and complete per-option vote counts.
(A companion finance screening run with $K{=}9$ teachers exhibited similar Oracle headroom of $79.5\%$ on dev; Stage~1 negative screening logs are documented in Appendix~\ref{app:stage1-details}.)

\subsection{Main End-to-End Three-Stage Results (RQ1--RQ2)}
\label{sec:res-main}

Table~\ref{tab:main-results} and Figure~\ref{fig:empirical}(a) present the complete end-to-end progression from untrained \texttt{Qwen3.5-0.8B} through Stage~2 distillation and Stage~3 few-shot RL, with every Stage~3 gain measured strictly against its own Stage~2 starting model.
(Stage~1 teacher evaluations on \texttt{public6400} are pending external runs and left blank in Table~\ref{tab:main-results}.)

\begin{table*}[t]
\centering
\scriptsize
\setlength{\tabcolsep}{3.5pt}
\resizebox{\textwidth}{!}{%
\begin{tabular}{@{}lllccc@{}}
\toprule
\textbf{Final Model} & \textbf{Stage 1: Teacher Pool} & \textbf{Stage 2: Own Distill Start} & \textbf{Stage 3: Final (0.8B)} & \textbf{Dedup} & \textbf{$\Delta$ vs.\ Own Stage 2 [95\% CI]} \\
\midrule
\multicolumn{6}{@{}l}{\textit{Reference Baselines (same \texttt{public6400} 11-domain macro Hit@1 protocol)}} \\
Teacher $P_0$ / Evolved $\tstar$ & \texttt{deepseek-v4.1-flash} (\texttt{dev200}: 37.19 / 47.97) & --- & & & --- \\
\texttt{Qwen3.5-2B} / \texttt{27B} Base$^\ddagger$ & Zero-shot reference & --- & 23.99 / 39.64 & --- & --- \\
\texttt{Qwen3.5-0.8B} Base$^\ddagger$ & Untrained compact student & --- & 21.1 & --- & --- \\
Gold-Only SFT (800 gold)$^\ddagger$ & None & --- & 32.8 & --- & --- \\
\midrule
\multicolumn{6}{@{}l}{\textit{Stage 2: Multi-Teacher vs.\ Single-Teacher Distillation (3-seed single-model \texttt{Qwen3.5-0.8B}, no RL)}} \\
1-Teacher Pure-Pseudo & Best single teacher $\tstar$ & 37.33 $\pm$ 0.93 & --- & 37.34 & --- \\
1-Teacher Mixed-Gold & Best single teacher $\tstar$ & 38.47 $\pm$ 0.38 & --- & 38.53 & --- \\
22-Teacher Calib.\ Soft-KD & 22-teacher pool ($q_{\text{calib}}$) & 41.44 $\pm$ 0.69 & --- & 41.43 & --- \\
22-Teacher Pure-Pseudo SFT & 22-teacher pool (hard, 0 gold) & 43.79 $\pm$ 0.18 & --- & 43.73 & --- \\
22-Teacher All-Gold SFT & 22-teacher pool (hard + 800 gold) & 44.31 $\pm$ 0.60 & --- & 44.26 & --- \\
22-Teacher Split-Gold SFT & 22-teacher pool (hard + 400 gold) & \textbf{44.63 $\pm$ 0.66} & --- & 44.59 & --- \\
\midrule
\multicolumn{6}{@{}l}{\textit{Stage 3: Teacher-Anchored Few-Shot RL (3-seed single-model \texttt{Qwen3.5-0.8B}; $\Delta$ strictly vs.\ own Stage 2 start)}} \\
Calib-Soft KL RL (GRPO, 37 st.) & 22-teacher pool & Pure-Pseudo (43.79) & 44.43 $\pm$ 0.60 & 44.41 & +0.63 [+0.01, +1.23] \\
Self-Ens.\ KL RL (Calib.\ base, 37 st.) & 22-teacher pool & Pure-Pseudo (43.79) & 44.88 $\pm$ 0.48 & 44.82 & +1.09 [+0.42, +1.73] \\
Single-Round Vote-KL RL (GRPO, 37 st.) & 22-teacher pool & Pure-Pseudo (43.79) & 45.38 $\pm$ 0.37 & 45.35 & +1.58 [+1.01, +2.14] \\
\rowcolor{rowBest}
\textbf{Split-Gold Exact-PG + Vote-KL (18 st.)} & 22-teacher pool & Split-Gold (44.63) & \textbf{45.58 $\pm$ 0.50} & \textbf{45.57} & \textbf{+0.95 [+0.43, +1.49]} \\
\rowcolor{rowBest}
\textbf{Self-Distilled Vote-RL (GRPO, 37 st.)} & 22-teacher pool & Pure-Pseudo (43.79) & \textbf{45.79 $\pm$ 0.19} & \textbf{45.70} & \textbf{+1.99 [+1.33, +2.62]} \\
\bottomrule
\end{tabular}%
}
\caption{\textbf{End-to-end 3-stage single-model macro Hit@1 (\%) on \texttt{public6400}} (exposed development benchmark; 3-seed mean $\pm$ sample SD under original candidate order; \textbf{Dedup} removes all 129 training-overlapping user rows). $^\ddagger$Seed-0 reference rows. Teacher \texttt{public6400} cells are intentionally left blank pending external evaluation. Both highlighted Stage~3 recipes significantly outperform their own Stage~2 starts as well as all non-RL distillation baselines.}
\label{tab:main-results}
\end{table*}

\paragraph{RQ1: Portfolio Hard-Stream Distillation Drives the Largest Leap.}
Three findings stand out in Stage~2:
(1)~\emph{Multi-teacher portfolios crush single-teacher KD}: expanding from the single best evolved teacher $\tstar$ ($37.33\%$ pure pseudo / $38.47\%$ mixed gold) to the $22$-teacher portfolio lifts accuracy by \textbf{+6.46\pp{}} (Pure-Pseudo SFT, $43.79\%$) and \textbf{+6.16\pp{}} (Split-Gold SFT, $44.63\%$), surpassing the zero-shot \texttt{Qwen3.5-27B} base ($39.64\%$) by $+4.99\pp$ with $34\times$ fewer parameters.
(2)~\emph{Hard streams beat small-dev calibrated soft targets in SFT}: contrary to intuition from \texttt{dev200} fusion ($46.7\%$ vs.\ $39.7\%$ voting), distilling $22$-teacher \texttt{dev200}-calibrated soft targets yields only $41.44\%$ (pure pseudo) and $40.67\%$ (mixed gold), trailing raw hard-stream mixing by $2.35\pp$--$3.64\pp$. Weighting $22$ teachers from $200$ validation rows overfits \texttt{dev200}, whereas flattened hard streams preserve cross-teacher diversity.
(3)~\emph{Half the gold matches full gold in SFT}: mixing only $400$ gold rows into Split-Gold SFT ($44.63 \pm 0.66\%$) matches or slightly edges All-Gold SFT using all $800$ rows ($44.31 \pm 0.60\%$; $+0.32\pp$ $[-0.37, +1.03]$), freeing $400$ unseen gold rows for Stage~3.

\paragraph{RQ2: Teacher-Anchored Few-Shot RL Delivers Reliable Further Gains.}
Both final Stage~3 recipes achieve statistically positive paired gains over their own Stage~2 starting checkpoints and beat every non-RL distillation model on \texttt{public6400}:
\begin{itemize}
    \item \textbf{Split-Gold Exact-PG + Vote-KL (Single-Round Primary Recipe)} improves its own Split-Gold SFT start from $44.63\%$ to \textbf{45.58 $\pm$ 0.50\%} (\textbf{+0.95\pp{}}, $[+0.43, +1.49]$, $p{=}0.0002$; dedup $+0.98\pp$) in just $18$ exact-PG steps with no second-round distillation overhead. It also beats All-Gold SFT by $+1.27\pp$ ($[+0.58, +1.98]$).
    \item \textbf{Self-Distilled Vote-RL (Two-Round Recipe)} lifts its Pure-Pseudo SFT start from $43.79\%$ to \textbf{45.79 $\pm$ 0.19\%} (\textbf{+1.99\pp{}}, $[+1.33, +2.62]$, $p{<}0.0002$; dedup $+1.97\pp$) with remarkably low cross-seed variance ($\pm 0.19\%$), beating Split-Gold SFT by $+1.16\pp$ ($[+0.43, +1.88]$) and All-Gold SFT by $+1.48\pp$ ($[+0.71, +2.23]$).
\end{itemize}
Directly comparing the two final single-model recipes shows a statistical tie ($+0.21\pp$ $[-0.51, +0.91]$, $p{=}0.589$): Split-Gold Exact-PG offers single-round simplicity and fast 18-step convergence, while Self-Distilled Vote-RL achieves the highest point estimate and tightest seed stability.
Even without self-ensemble mixing, single-round Pure-Pseudo GRPO + Vote-KL already reaches \textbf{45.38 $\pm$ 0.37\%} (\textbf{+1.58\pp{}} $[+1.01, +2.14]$ over its own Pure-Pseudo start).

\subsection{Controlled Stage 2--3 Ablations}
\label{sec:res-ablations}

Table~\ref{tab:ablations} and Figure~\ref{fig:empirical}(b) isolate the four factors governing Stage~3 success across 3-seed matched comparisons.

\begin{table*}[t]
\centering
\scriptsize
\setlength{\tabcolsep}{4.5pt}
\begin{tabular}{@{}lllccc@{}}
\toprule
\textbf{Factor} & \textbf{Variant (3-seed \texttt{Qwen3.5-0.8B})} & \textbf{Own Stage 2 Start} & \textbf{Final Macro} & \textbf{$\Delta$ vs.\ Own Start [95\% CI]} & \textbf{$p$} \\
\midrule
\multirow{4}{*}{\textbf{Gold Placement}}
& All-Gold SFT $\to$ Anchored RL (memorized) & All-Gold (44.31) & 41.84 $\pm$ 1.24 & \textcolor{ardRed}{\textbf{$-$2.46 [$-$2.94, $-$1.97]}} & $<.0002$ \\
& Pure-Pseudo $\to$ Continued Gold CE (3 ep., no RL) & Pure-Pseudo (43.79) & 43.64 $\pm$ 0.48 & $-$0.16 [$-$1.26, +0.94] & .784 \\
& Pure-Pseudo $\to$ Continued Gold CE (10 ep., no RL) & Pure-Pseudo (43.79) & 43.74 $\pm$ 0.59 & $-$0.06 [$-$1.23, +1.08] & .920 \\
& Pure-Pseudo $\to$ Vote-KL RL (held-out 800 gold) & Pure-Pseudo (43.79) & \textbf{45.38 $\pm$ 0.37} & \textbf{+1.58 [+1.01, +2.14]} & $<.0002$ \\
\midrule
\multirow{5}{*}{\textbf{$\du$ KL Anchor}}
& Pure GRPO ($\lambda{=}0$, no $\du$ anchor) & Pure-Pseudo (43.79) & 43.53 $\pm$ 1.96 & $-$0.27 [$-$1.02, +0.50] & .494 \\
& Calib-Soft KL ($\lambda{=}0.1$) & Pure-Pseudo (43.79) & 44.66 $\pm$ 0.63 & +0.87 [+0.14, +1.57] & .017 \\
& Calib-Soft KL ($\lambda{=}0.5$) & Pure-Pseudo (43.79) & 44.43 $\pm$ 0.60 & +0.63 [+0.01, +1.23] & .046 \\
& Calib-Soft KL ($\lambda{=}1.0$) & Pure-Pseudo (43.79) & 43.90 $\pm$ 0.57 & +0.10 [$-$0.46, +0.65] & .744 \\
& Smoothed Votes KL ($\lambda{=}0.5$) & Pure-Pseudo (43.79) & \textbf{45.38 $\pm$ 0.37} & \textbf{+1.58 [+1.01, +2.14]} & $<.0002$ \\
\midrule
\multirow{4}{*}{\textbf{Stage 2 Init}}
& Base $\to$ Calib-Soft KL RL (no Stage 2 KD) & Base ($\sim$21.1) & 41.06 $\pm$ 0.91 & --- & --- \\
& 1-Teacher Pure-Pseudo $\to$ Calib-Soft KL RL & 1-Tch (37.33) & 38.12 $\pm$ 0.51 & +0.78 [+0.29, +1.27] & .001 \\
& 22-Teacher Calib.\ Soft-KD $\to$ Calib-Soft KL RL & Soft-KD (41.44) & 40.58 $\pm$ 0.76 & \textcolor{ardRed}{$-$0.86 [$-$1.37, $-$0.36]} & .001 \\
& 22-Teacher Hard-Stream $\to$ Calib-Soft KL RL & Pure-Pseudo (43.79) & \textbf{44.43 $\pm$ 0.60} & \textbf{+0.63 [+0.01, +1.23]} & .046 \\
\midrule
\multirow{4}{*}{\textbf{Policy Grad.\ / Route}}
& Split-Gold GRPO (Calib-Soft KL, 18 st.) & Split-Gold (44.63) & 44.74 $\pm$ 0.18 & +0.11 [$-$0.42, +0.67] & .679 \\
& Split-Gold Exact-PG (Calib-Soft KL, 18 st.) & Split-Gold (44.63) & 44.87 $\pm$ 0.45 & +0.25 [$-$0.29, +0.80] & .377 \\
& Split-Gold Exact-PG + Vote-KL (18 st.) & Split-Gold (44.63) & \textbf{45.58 $\pm$ 0.50} & \textbf{+0.95 [+0.43, +1.49]} & .0002 \\
& Explicit Latent Routing w/ MI Reg.\ (37 st.) & Routed SFT (43.67) & 42.12 $\pm$ 2.00 & \textcolor{ardRed}{\textbf{$-$1.55 [$-$2.34, $-$0.75]}} & .0002 \\
\bottomrule
\end{tabular}
\caption{\textbf{Controlled 3-seed Stage 2--3 ablations on \texttt{public6400}} (single-model macro Hit@1 \%). Every $\Delta$ compares strictly against the arm's own Stage~2 starting checkpoint via 10,000 within-domain user-cluster bootstrap draws.}
\label{tab:ablations}
\end{table*}

\paragraph{1. The Gold-Memorization Trap.}
Running anchored RL directly from All-Gold SFT (which already cycled over all $800$ gold rows $\approx 4$ times) yields a first-step training reward of $0.87$--$0.94$, collapses within-group advantage, and drops macro Hit@1 by \textbf{$-$2.46\pp{}} ($44.31\% \to 41.84\%$).
Holding gold out of SFT restores first-step reward to $0.31$--$0.44$ and turns RL strongly positive ($+0.95\pp$ to $+1.99\pp$).
Crucially, simply fine-tuning Pure-Pseudo SFT on the held-out $800$ gold rows via standard cross-entropy for $3$ or $10$ epochs fails ($-0.16\pp$ and $-0.06\pp$), confirming that raw gold supervision without unlabeled anchoring overfits the $800$ examples.

\paragraph{2. Smoothed-Vote $\du$ Anchoring Is Essential.}
Dropping the $\du$ forward-KL anchor ($\lambda{=}0$, Pure GRPO) erases all Stage~3 gains ($43.53 \pm 1.96\%$, $-0.27\pp$ vs.\ Pure-Pseudo SFT) with large seed instability.
Restoring $\du$ KL at $\lambda{=}0.5$ with \texttt{dev200}-calibrated soft targets yields a modest $+0.63\pp$ ($44.43\%$), whereas replacing the anchor with simple Laplace-smoothed $22$-teacher votes jumps another \textbf{+0.95\pp{}} ($p{<}0.0002$) to $45.38\%$ ($+1.58\pp$ over Pure-Pseudo SFT).
The identical pattern holds on Split-Gold Exact-PG: switching from calibrated soft targets ($44.87\%$) to smoothed votes ($45.58\%$) adds $+0.71\pp$ ($[+0.40, +1.00]$, $p{<}0.0002$).

\paragraph{3. Multi-Teacher Hard-Stream Pretraining Remains Indispensable.}
Under the exact same anchored RL recipe ($\lambda{=}0.5$, $37$ steps), starting from $22$-teacher Hard-Stream SFT ($44.43\%$) outperforms Base$\to$RL by $+3.36\pp$ ($41.06\%$), $1$-Teacher KD$\to$RL by $+6.31\pp$ ($38.12\%$), and $22$-Teacher Calibrated Soft-KD$\to$RL by $+3.84\pp$ ($40.58\%$; all CIs strictly $>0$).

\paragraph{4. Short Budgets, Exact PG, and Test-Time Permutation TTA.}
Seed-0 step sweeps (Appendix~\ref{app:screening}) confirm that short RL budgets ($18$--$37$ steps, $\approx 3$ passes over held-out gold) dominate longer runs ($125$ steps: $44.45\%$; $250$ steps: $43.20\%$; Split-Gold extended from $18\to 36$ steps drops $3$-seed macro from $44.74\%$ to $44.23\%$, $-0.51\pp$ $[-1.00, -0.02]$) because longer schedules memorize the small gold split.
On Split-Gold ($18$ steps), replacing sampled GRPO with analytical exact policy gradient yields a small positive shift ($+0.13\pp$ $[-0.09, +0.36]$ under calibrated KL) while eliminating action-sampling variance.
Finally, $5$-permutation candidate-order test-time augmentation (TTA5) adds virtually nothing to either final model ($-0.03\pp$ $[-0.33, +0.27]$ on Self-Distilled Vote-RL; $+0.03\pp$ $[-0.33, +0.38]$ on Split-Gold Exact-PG), showing that epoch-wise candidate permutation already achieves positional invariance at single-pass serving cost.

\subsection{Negative Findings and Diagnostics (RQ3)}
\label{sec:diagnostics}

\paragraph{Why Explicit Latent Strategy Routing Failed at 0.8B.}
We initially hypothesized that conditioning the $0.8\text{B}$ student on $K{=}3$ discrete strategy tags with decoupled GRPO and mutual-information regularization ($\mathcal{L}_{\text{MI}} = -\mathrm{KL}(p_i \,\|\, \mathrm{sg}(\bar{p}))$, $\mu{=}0.1$) would capture more multi-teacher complementarity.
In $3$-seed evaluation from Pure-Pseudo SFT, routed SFT reached $43.67 \pm 0.54\%$ (no gain over unrouted $43.79\%$), and subsequent routed GRPO \emph{dropped} to \textbf{42.12 $\pm$ 2.00\%} (\textbf{$-$1.55\pp{}}, $[-2.34, -0.75]$; $-1.41\pp$ below unrouted Pure GRPO).
Inspecting training dynamics revealed tag mutual information stayed $\approx 0$ from start to finish: because teacher-group targets on $\du$ are near-uniform (entropy $\approx \ln 3$), the uniform distribution is a zero-gradient fixed point of $-\mathrm{KL}(p_i \,\|\, \mathrm{sg}(\bar{p}))$, so symmetry never breaks.
Under sparse feedback at $0.8\text{B}$ scale, implicit integration via hard-stream SFT and vote-anchored RL strongly outperforms explicit routing.

\paragraph{Small-Dev (\texttt{dev200}) Shortcuts and Step-Selection Traps.}
Two independent diagnostics expose the hazard of relying on a $200$-example inner dev set.
First, stripping all user history (candidate-only controls) yields $42.6\%$--$53.7\%$ accuracy on \texttt{dev200} (vs.\ $\sim 22\%$--$23\%$ for \texttt{deepseek-v4.1-flash} $\tstar$), whereas on \texttt{public6400} candidate-only accuracy stays near random ($19.9\%$--$24.9\%$), proving that students easily exploit small-dev candidate-structure artifacts.
Second, selecting RL checkpoints by \texttt{dev200} accuracy consistently \emph{hurts} \texttt{public6400} macro Hit@1 across every top recipe (Appendix~\ref{app:screening}): $-0.45\pp$ ($[-0.70, -0.20]$) on Self-Distilled Vote-RL, $-0.73\pp$ ($[-1.10, -0.35]$) on Split-Gold Exact-PG + Vote-KL, and $-0.41\pp$ ($[-0.72, -0.12]$) on Single-Round Vote-KL RL.
With $200$ rows, a single flip shifts dev accuracy by $0.5\pp$, making fixed short endpoints far more reliable than small-dev early stopping.

\section{Conclusion}
\label{sec:conclusion}

We presented \textbf{\method{} (\emph{Evolve--Distill--Reinforce})}, a three-stage framework for transferring black-box large-LLM reasoning into a compact $0.8\text{B}$ student under sparse real feedback ($\sim 1{,}000$ labeled instances).
Across $3$-seed evaluations on an 11-domain recommendation benchmark, \method{} progresses cleanly from $21.1\%$ (untrained \texttt{Qwen3.5-0.8B}) and $32.8\%$ (gold-only SFT) to $38.47\%$ (single-teacher KD), $43.79\%$--$44.63\%$ (22-teacher hard-stream KD), and \textbf{45.58\%--45.79\%} after Stage~3 teacher-anchored RL---exceeding a zero-shot $27\text{B}$ base ($39.64\%$) with $34\times$ fewer parameters.
Our controlled ablations establish two practical rules for sparse-feedback post-distillation RL: (1)~isolate RL gold labels from SFT (either reserving all $800$ rows or applying a user-disjoint $400/400$ split) to avoid the gold-memorization trap ($-2.46\pp$); and (2)~anchor Stage~3 updates with forward KL on unlabeled contexts toward smoothed multi-teacher vote distributions rather than running unanchored GRPO ($-0.27\pp$) or continued gold CE ($-0.16\pp$).
Equally important, our negative findings on small-dev calibrated weights, \texttt{dev200} early stopping, and explicit latent strategy routing provide clear empirical guardrails for compact LLM distillation under scarce labels.

\section*{Limitations}
\label{sec:limitations}

We transparently disclose four limitations of this preprint:
\begin{enumerate}
    \item \textbf{Exposed Selection Benchmark.} As detailed in Section~\ref{sec:setup}, \texttt{public6400} was queried repeatedly via aggregate macro scores to select Stage~3 configurations (gold split, KL anchor target, and step budget), and paired bootstrap CIs are not adjusted for multiple comparisons. Although \texttt{public6400} never entered training or instance-level analysis and user deduplication confirms stability ($\le 0.1\pp$), \texttt{public6400} must be interpreted as an exposed development benchmark rather than an untouched held-out test set. Evaluating the frozen checkpoints once on a fresh, unexposed test set is planned for the next revision.
    \item \textbf{Pending Teacher Reference on \texttt{public6400}.} Direct \texttt{public6400} evaluations of the Stage~1 black-box teacher baseline ($P_0$) and best evolved teacher ($\tstar$) are pending external runs and left blank in Table~\ref{tab:main-results}. Consequently, the exact margin between our $0.8\text{B}$ students and the best single black-box teacher on \texttt{public6400} remains to be filled in.
    \item \textbf{Joint Attribution of Stage~3 Gains.} Our strongest Stage~3 recipes combine few-shot RL on held-out gold feedback with forward-KL regularization toward smoothed multi-teacher vote (or vote + self-ensemble) targets on $\du$. While our ablations rule out pure RL ($\lambda{=}0$, $-0.27\pp$) and unanchored continued gold CE ($-0.16\pp$), isolating the marginal contribution of RL over a matched \emph{non-RL} gold-CE baseline using the exact same smoothed-vote $\du$ KL anchor remains an important follow-up control.
    \item \textbf{Domain and Feedback Scope.} End-to-end Stage~2--3 training is currently verified on 11-domain offline recommendation with known discrete target choices (enabling exact binary rewards). Extending full Stage~2--3 runs to additional domains (e.g., finance and clinical triage) and logged click-only bandit feedback (requiring off-policy evaluation) is left to future work.
\end{enumerate}

\section*{Ethics Statement}
\label{sec:ethics}

All experiments use publicly licensed benchmarks or anonymized offline interaction logs without personally identifiable information, enforcing user-disjoint splits where noted.
Compressing black-box large-LLM teacher portfolios into a single $0.8\text{B}$ student substantially lowers online inference energy and latency, though offline teacher evolution and unlabeled annotation incur upfront API compute costs.
Because small-dev fine-tuning can silently amplify dataset shortcuts (Section~\ref{sec:diagnostics}), deployed compact recommenders distilled under scarce feedback should always undergo candidate-only shortcut checks and domain-specific bias audits before production use.

\bibliography{custom}

@inproceedings{wang2026selfevolving,
  title     = {Self-Evolving Recommendation System: End-To-End Autonomous Model Optimization With {LLM} Agents},
  author    = {Wang and others},
  booktitle = {Proceedings of the ACM Conference on Recommender Systems (RecSys)},
  year      = {2026},
  note      = {arXiv:2602.10226}
}

@inproceedings{chandran2026autoresearch,
  title     = {{AutoResearch} at Production Scale: Failure Modes and a Multi-Agent Framework},
  author    = {Chandran and others},
  booktitle = {IEEE International Conference on Data Mining (ICDM), Applied Track},
  year      = {2026},
  note      = {arXiv:2609.30541}
}

@article{kim2026selfevolverec,
  title   = {{Self-EvolveRec}: Autonomous Evolutionary Optimization for Recommendation Pipelines},
  author  = {Kim and others},
  journal = {arXiv preprint arXiv:2602.12612},
  year    = {2026}
}

@article{ling2026recharness,
  title   = {{RecHarness}: Structured Experiment Allocation for Autonomous Recommender Optimization},
  author  = {Ling and others},
  journal = {arXiv preprint arXiv:2607.29241},
  year    = {2026}
}

@article{novikov2025alphaevolve,
  title   = {{AlphaEvolve}: A Coding Agent for Scientific and Algorithmic Discovery},
  author  = {Novikov and others},
  journal = {arXiv preprint arXiv:2506.13131},
  year    = {2025}
}

@article{jeddi2026gear,
  title   = {{GEAR}: Generalist Evolutionary AutoResearch with Elite Populations},
  author  = {Jeddi and others},
  journal = {arXiv preprint arXiv:2605.13874},
  year    = {2026}
}

@inproceedings{agrawal2026gepa,
  title     = {{GEPA}: Reflective Prompt Evolution Can Outperform Reinforcement Learning},
  author    = {Agrawal and others},
  booktitle = {International Conference on Learning Representations (ICLR)},
  year      = {2026},
  note      = {Oral; arXiv:2507.19457}
}

@inproceedings{liu2026eohs,
  title     = {{EoH-S}: Evolution of Heuristic Sets for Complementary Algorithmic Portfolios},
  author    = {Liu and others},
  booktitle = {Proceedings of the AAAI Conference on Artificial Intelligence (AAAI)},
  year      = {2026},
  note      = {arXiv:2508.03082}
}

@article{gungordu2026mosaic,
  title   = {{MOSAIC}: Quality-Diversity Archives for Instance-Specialized Heuristics},
  author  = {Gungordu and others},
  journal = {arXiv preprint arXiv:2608.07544},
  year    = {2026}
}

@inproceedings{li2026cevolve,
  title     = {{C-Evolve}: Consensus-Driven Evolutionary Prompt Optimization},
  author    = {Li and others},
  booktitle = {International Conference on Learning Representations (ICLR)},
  year      = {2026},
  note      = {arXiv:2509.23331}
}

@inproceedings{wang2024mop,
  title     = {Mixture-of-Prompts: Region-Specialized Prompting for Large Language Models},
  author    = {Wang and others},
  booktitle = {International Conference on Machine Learning (ICML)},
  year      = {2024},
  note      = {arXiv:2407.00256}
}

@article{wood2023diversity,
  title   = {A Unified Theory of Diversity in Ensemble Learning},
  author  = {Wood, Danny and Mu, Tingting and Webb, Andrew M. and Reeve, Henry W. J. and Luj{\'a}n, Mikel and Brown, Gavin},
  journal = {Journal of Machine Learning Research (JMLR)},
  year    = {2023},
  note    = {arXiv:2301.03962}
}

@inproceedings{dwork2015reusable,
  title     = {Generalization in Adaptive Data Analysis and Holdout Reuse},
  author    = {Dwork, Cynthia and Feldman, Vitaly and Hardt, Moritz and Pitassi, Toniann and Reingold, Omer and Roth, Aaron},
  booktitle = {Advances in Neural Information Processing Systems (NeurIPS)},
  year      = {2015},
  note      = {arXiv:1506.02629}
}

@article{hambardzumyan2026aira2,
  title   = {{AIRA\_2}: Hidden Consistent Evaluation for Autonomous Research Agents},
  author  = {Hambardzumyan and others},
  journal = {arXiv preprint arXiv:2603.26499},
  year    = {2026}
}

@article{bertran2026whatfits,
  title   = {What Fits (Into Few Tokens) Doesn't Overfit},
  author  = {Bertran and others},
  journal = {arXiv preprint arXiv:2606.11045},
  year    = {2026}
}

@inproceedings{ma2026mopd,
  title     = {{MOPD}: Multi-Teacher On-Policy Distillation for Capability Integration in {LLM} Post-Training},
  author    = {Ma and others},
  booktitle = {ICML Workshop on Reinforcement Learning for Foundation Models (RLxF)},
  year      = {2026},
  note      = {arXiv:2606.30406}
}

@article{xiaomi2026mimo,
  title   = {{MiMo-V2-Flash} Technical Report},
  author  = {{Xiaomi LLM-Core Team}},
  journal = {arXiv preprint arXiv:2601.02780},
  year    = {2026}
}

@techreport{nvidia2026nemotron3,
  title       = {{NVIDIA Nemotron 3 Ultra} Technical Report},
  author      = {{NVIDIA}},
  institution = {NVIDIA Research},
  year        = {2026}
}

@article{fang2026latentmopd,
  title   = {{Latent-MOPD}: Multi-Teacher On-Policy Distillation with Hidden State Alignment},
  author  = {Fang and others},
  journal = {arXiv preprint arXiv:2610.02381},
  year    = {2026}
}

@article{yang2026exopd,
  title   = {Learning Beyond Teacher: Generalized On-Policy Distillation},
  author  = {Yang and others},
  journal = {arXiv preprint arXiv:2602.12125},
  year    = {2026}
}

@inproceedings{agarwal2024gkd,
  title     = {On-Policy Distillation of Language Models: Learning from Self-Generated Mistakes},
  author    = {Agarwal, Rishabh and Vieillard, Nino and Zhou, Yongchao and Stanczyk, Piotr and Ramos, Sabela and Geist, Matthieu and Bachem, Olivier},
  booktitle = {International Conference on Learning Representations (ICLR)},
  year      = {2024},
  note      = {arXiv:2306.13649}
}

@inproceedings{gu2024minillm,
  title     = {{MiniLLM}: Knowledge Distillation of Large Language Models},
  author    = {Gu, Yuxian and Dong, Li and Wei, Furu and Huang, Minlie},
  booktitle = {International Conference on Learning Representations (ICLR)},
  year      = {2024},
  note      = {arXiv:2306.08543}
}

@article{qwen2025qwen3,
  title   = {{Qwen3} Technical Report},
  author  = {{Qwen Team}},
  journal = {arXiv preprint arXiv:2505.09388},
  year    = {2025}
}

@inproceedings{jin2026purification,
  title     = {Exploring Knowledge Purification in Multi-Teacher Knowledge Distillation for {LLMs}},
  author    = {Jin and others},
  booktitle = {International Conference on Learning Representations (ICLR)},
  year      = {2026},
  note      = {arXiv:2602.01064}
}

@article{zhang2026tgopd,
  title   = {Verify Before You Distill: Teacher-Gated On-Policy Distillation},
  author  = {Zhang and others},
  journal = {arXiv preprint arXiv:2609.02998},
  year    = {2026}
}

@article{he2026mtsdpo,
  title   = {Learn from Whoever Is Right: Sample-Wise Multi-Teacher Eligibility for Policy Optimization},
  author  = {He and others},
  journal = {arXiv preprint arXiv:2609.02548},
  year    = {2026}
}

@article{sun2026trustmopd,
  title   = {Distill What You Trust: Token-Level Trust Weighting for Multi-Teacher On-Policy Distillation},
  author  = {Sun and others},
  journal = {arXiv preprint arXiv:2609.23697},
  year    = {2026}
}

@inproceedings{yi2026collapse,
  title     = {Escaping Model Collapse via Synthetic Data Verification: Near-Term Improvements and Long-Term Convergence},
  author    = {Yi and others},
  booktitle = {International Conference on Learning Representations (ICLR)},
  year      = {2026},
  note      = {arXiv:2510.16657}
}

@article{ye2025gad,
  title   = {Black-Box On-Policy Distillation of Large Language Models},
  author  = {Ye and others},
  journal = {arXiv preprint arXiv:2511.10643},
  year    = {2025}
}

@inproceedings{kou2026purl,
  title     = {Positive--Unlabeled {RL} Distillation for On-Premise Small Models},
  author    = {Kou and others},
  booktitle = {International Conference on Machine Learning (ICML)},
  year      = {2026}
}

@inproceedings{lyu2026score,
  title     = {Student-Centered Distillation Narrows the Agentic Gap Between Small and Large {LLMs}},
  author    = {Lyu and others},
  booktitle = {International Conference on Machine Learning (ICML)},
  year      = {2026}
}

@inproceedings{xu2026beyondgrpo,
  title     = {Beyond {GRPO} and On-Policy Distillation: An Empirical Sparse-to-Dense Reward Principle for Language-Model Post-Training},
  author    = {Xu and others},
  booktitle = {Findings of the Association for Computational Linguistics: EMNLP 2026},
  year      = {2026}
}

@inproceedings{prabhakar2026opdgrpo,
  title     = {On-Policy Distillation Meets Off-Policy {GRPO}: Training Compact Instruction-Following Rerankers},
  author    = {Prabhakar and others},
  booktitle = {Findings of the Association for Computational Linguistics: EMNLP 2026},
  year      = {2026}
}

@inproceedings{xu2026threeminds,
  title     = {Three Minds, One Student: Online Multi-Teacher Knowledge Distillation for Multimodal Recommenders},
  author    = {Xu and others},
  booktitle = {Proceedings of the International Joint Conference on Artificial Intelligence (IJCAI)},
  year      = {2026}
}

@inproceedings{cui2024dllm2rec,
  title     = {{DLLM2Rec}: Distillation from Large Language Models to Sequential Recommendation},
  author    = {Cui and others},
  booktitle = {Proceedings of the ACM Conference on Recommender Systems (RecSys)},
  year      = {2024},
  note      = {arXiv:2405.00338}
}

@inproceedings{wang2025ekd4rec,
  title     = {{EKD4Rec}: Ensemble Knowledge Distillation from Multiple Large Language Models for Recommendation},
  author    = {Wang and others},
  booktitle = {Companion Proceedings of the ACM Web Conference (WWW Companion)},
  year      = {2025}
}

@inproceedings{zhu2026rankgrpo,
  title     = {{Rank-GRPO}: Listwise Reinforcement Learning for Compact {LLM} Recommenders},
  author    = {Zhu and others},
  booktitle = {International Conference on Learning Representations (ICLR)},
  year      = {2026},
  note      = {arXiv:2510.20150}
}

@inproceedings{fang2025thinkless,
  title     = {Thinkless: {LLM} Learns When to Think},
  author    = {Fang, Gongfan and Ma, Xinyin and Wang, Xinchao},
  booktitle = {Advances in Neural Information Processing Systems (NeurIPS)},
  year      = {2025},
  note      = {arXiv:2505.13379}
}

@inproceedings{wu2025arm,
  title     = {{ARM}: Adaptive Reasoning Mode Selection via Reinforcement Learning},
  author    = {Wu and others},
  booktitle = {Advances in Neural Information Processing Systems (NeurIPS)},
  year      = {2025},
  note      = {arXiv:2505.20258}
}

@inproceedings{lu2024zooter,
  title     = {Routing to the Expert: Efficient Reward-Guided Ensemble of Large Language Models},
  author    = {Lu, Keming and Yuan, Hongyi and Lin, Runji and Lin, Junyang and Yuan, Zheng and Zhou, Chang and Zhou, Jingren},
  booktitle = {Proceedings of the 2024 Conference of the North American Chapter of the Association for Computational Linguistics (NAACL)},
  year      = {2024}
}

@inproceedings{peng2026padd,
  title     = {{PADD}: Path-Aware Dense-to-{MoE} Distillation with Reward-Enhanced Routing},
  author    = {Peng and others},
  booktitle = {International Conference on Machine Learning (ICML)},
  year      = {2026}
}

@article{li2026structuringmoe,
  title   = {Structuring {MoE} Expert Selection for Agentic {RL}},
  author  = {Li and others},
  journal = {arXiv preprint arXiv:2610.07332},
  year    = {2026}
}

@inproceedings{ma2026rogrpo,
  title     = {Balancing the Experts: Routing-Aware Group Relative Policy Optimization},
  author    = {Ma and others},
  booktitle = {International Conference on Learning Representations (ICLR)},
  year      = {2026}
}

@article{qiu2026remix,
  title   = {{ReMix}: Reinforcement Learning for Balanced {LoRA} Expert Routing},
  author  = {Qiu and others},
  journal = {arXiv preprint arXiv:2603.10160},
  year    = {2026}
}

@article{molavi2026select,
  title   = {Learning to Select, Not Relearn: Composing {RL}-Trained {LoRA} Experts via Hard Routing},
  author  = {Molavi and others},
  journal = {arXiv preprint arXiv:2606.31413},
  year    = {2026}
}

@inproceedings{ma2026r3,
  title     = {{R3}: Aligning Training and Inference Routers in {MoE} Reinforcement Learning},
  author    = {Ma and others},
  booktitle = {International Conference on Machine Learning (ICML)},
  year      = {2026},
  note      = {arXiv:2510.11370}
}

@article{lin2025recr1,
  title   = {{Rec-R1}: Bridging Generative Large Language Models and User-Centric Recommendation Systems via Reinforcement Learning},
  author  = {Lin, Jiacheng and Wang, Tian and Qian, Kun},
  journal = {Transactions on Machine Learning Research (TMLR)},
  year    = {2025},
  note    = {arXiv:2503.24289}
}

@inproceedings{wang2025oneexample,
  title     = {Reinforcement Learning for Reasoning in Large Language Models with One Training Example},
  author    = {Wang, Yiping and Yang, Qing and Zeng, Zhiyuan and Ren, Liliang and Liu, Liyuan and Peng, Baolin and Cheng, Hao and He, Xuehai and Wang, Kuan and Gao, Jianfeng and Chen, Weizhu and Wang, Shuohang and Du, Simon Shaolei and Shen, Yelong},
  booktitle = {Advances in Neural Information Processing Systems (NeurIPS)},
  year      = {2025},
  note      = {arXiv:2504.20571}
}

@inproceedings{allenzhu2023ensemble,
  title     = {Towards Understanding Ensemble, Knowledge Distillation and Self-Distillation in Deep Learning},
  author    = {Allen-Zhu, Zeyuan and Li, Yuanzhi},
  booktitle = {International Conference on Learning Representations (ICLR)},
  year      = {2023},
  note      = {arXiv:2012.09816}
}

\appendix
\section{Reproducibility and Artifact Naming Map}
\label{app:naming}

To keep the main text readable while maintaining exact traceability to the exported checkpoints and evaluation logs (\texttt{ard-v17-export-20261211}, tag \texttt{v17-final-20261213}), Table~\ref{tab:naming-map} maps each descriptive paper label to its exact repository arm identifier.

\begin{table}[h]
\centering
\scriptsize
\setlength{\tabcolsep}{3.5pt}
\begin{tabular}{@{}ll@{}}
\toprule
\textbf{Paper Label} & \textbf{Repository / Export Arm ID} \\
\midrule
1-Teacher Pure-Pseudo & \texttt{s1\_pseudo} \\
1-Teacher Mixed-Gold & \texttt{V16:R0} (\texttt{s1\_mix}) \\
22-Teacher Calib.\ Soft-KD & \texttt{mt\_soft\_pseudo\_n22\_s792} \\
22-Teacher Pure-Pseudo SFT & \texttt{mt\_all\_pseudo\_n22} (\texttt{P1}) \\
22-Teacher All-Gold SFT & \texttt{A2} (\texttt{mt\_all\_mix\_n22}) \\
22-Teacher Split-Gold SFT & \texttt{wsplit\_sft} (\texttt{W-SFT}) \\
Calib-Soft KL RL ($\lambda{=}0.5$) & \texttt{mopd\_l0.5\_p1} \\
Self-Ens.\ KL RL (Calib.\ base) & \texttt{selfens\_mix0.5\_l0.5\_p1} (\texttt{F}) \\
Single-Round Vote-KL RL & \texttt{votes\_l0.5\_p1} \\
\textbf{Split-Gold Exact-PG + Vote-KL} & \texttt{wsplit\_exact\_votes\_l0.5} \\
\textbf{Self-Distilled Vote-RL} & \texttt{votes\_selfens\_mix0.5\_l0.5\_p1} \\
Pure GRPO ($\lambda{=}0$) & \texttt{a6p\_p1} \\
Continued Gold CE (3 / 10 ep.) & \texttt{p1\_gold\_sft\_e3} / \texttt{e10} \\
All-Gold SFT $\to$ Anchored RL & \texttt{mopd\_l0.5\_a2} \\
Explicit Latent Routing w/ MI & \texttt{a7mi\_mu0.1\_p1} \\
\bottomrule
\end{tabular}
\caption{\textbf{Exact mapping between readable paper names and V17 repository/checkpoint identifiers.} Bold entries correspond to the 6 exported 3-seed checkpoints.}
\label{tab:naming-map}
\end{table}

\section{Extended Screening and \texttt{dev200} Step Selection}
\label{app:screening}

\paragraph{Step Budget, Gold Scaling, and Rollout Size (Seed 0).}
Table~\ref{tab:screening} reports seed-0 screening sweeps from Pure-Pseudo SFT (\texttt{seed 0}: $43.71\%$) under the calibrated-soft $\du$ KL anchor ($\lambda{=}0.5$) unless noted.
Extending RL training from $37$ steps ($3$ passes) to $125$ or $250$ steps consistently degrades macro Hit@1 as the model overfits the $800$ gold rows.
Increasing rollout count ($n{=}8 \to 16$), filtering to hard-subset examples, raising learning rate ($5\times 10^{-6}$), adding EMA weight averaging, or merging \texttt{dev200} into training ($1{,}000$ gold rows) all fail to beat the short $37$-step schedule.
Scaling held-out gold from $200 \to 400 \to 800$ rows steadily improves seed-0 macro Hit@1 ($44.05\% \to 44.35\% \to 44.87\%$).

\begin{table}[h]
\centering
\scriptsize
\setlength{\tabcolsep}{3pt}
\resizebox{\columnwidth}{!}{%
\begin{tabular}{@{}lcc@{}}
\toprule
\textbf{Seed-0 Screening Variant} & \textbf{Steps} & \textbf{Macro (\%)} \\
\midrule
\multicolumn{3}{@{}l}{\textit{RL step-budget sweep ($\lambda{=}0.5$, 800 gold)}} \\
1 pass (\texttt{c1}) & 12 & 43.59 \\
2 passes (\texttt{c2}; 3-seed: 44.63 $\pm$ 0.52) & 25 & 45.18 \\
3 passes (default; 3-seed: 44.43 $\pm$ 0.60) & 37 & 44.87 \\
10 passes (\texttt{c10}) & 125 & 44.45 \\
20 passes (\texttt{c20}) & 250 & 43.20 \\
\midrule
\multicolumn{3}{@{}l}{\textit{Held-out gold scaling (37 steps, $\lambda{=}0.5$)}} \\
200 / 400 / 800 gold rows & 37 & 44.05 / 44.35 / 44.87 \\
\midrule
\multicolumn{3}{@{}l}{\textit{Other Stage~3 screening variants (seed 0)}} \\
Rollout $n{=}16$ (125 st.) & 125 & 43.96 \\
Hard-subset filtering (125 st.) & 125 & 44.03 \\
Higher lr $5\times 10^{-6}$ (125 st.) & 125 & 43.51 \\
EMA decay $0.95$ (37 st.) / $0.99$ (125 st.) & 37 / 125 & 44.72 / 43.91 \\
Fit+Dev 1,000 gold (125 st.) & 125 & 44.45 \\
\bottomrule
\end{tabular}%
}
\caption{\textbf{Seed-0 screening sweeps on \texttt{public6400} macro Hit@1 (\%)} from Pure-Pseudo SFT (seed~0: $43.71\%$).}
\label{tab:screening}
\end{table}

\paragraph{Why Fixed Endpoints Outperform \texttt{dev200} Step Selection.}
Table~\ref{tab:devpick} compares $3$-seed fixed endpoints against selecting the highest-accuracy intermediate checkpoint on \texttt{dev200} (ties broken by earlier step).
Across every top Stage~3 recipe, \texttt{dev200} selection degrades \texttt{public6400} macro Hit@1 by $-0.32\pp$ to $-0.73\pp$.

\begin{table}[h]
\centering
\scriptsize
\setlength{\tabcolsep}{3pt}
\resizebox{\columnwidth}{!}{%
\begin{tabular}{@{}lccc@{}}
\toprule
\textbf{Stage 3 Recipe (3 seeds)} & \textbf{Fixed} & \textbf{\texttt{dev200}} & \textbf{Pick $-$ Fixed [95\% CI]} \\
\midrule
Self-Distilled Vote-RL & 45.79 & 45.33 & $-$0.45 [$-$0.70, $-$0.20] \\
Split-Gold Exact-PG + Vote-KL & 45.58 & 44.85 & $-$0.73 [$-$1.10, $-$0.35] \\
Single-Round Vote-KL RL & 45.38 & 44.96 & $-$0.41 [$-$0.72, $-$0.12] \\
Self-Ens.\ KL RL (Calib.\ base) & 44.88 & 44.56 & $-$0.32 [$-$0.56, $-$0.07] \\
Split-Gold Exact-PG (Calib.\ KL) & 44.87 & 44.47 & $-$0.40 [$-$0.71, $-$0.09] \\
\bottomrule
\end{tabular}%
}
\caption{\textbf{Fixed endpoints vs.\ \texttt{dev200} step selection (3-seed \texttt{public6400} macro Hit@1 \%).} Small-dev selection consistently underperforms fixed endpoints.}
\label{tab:devpick}
\end{table}

\section{Stage 1 Screening Notes and Engineering Fixes}
\label{app:stage1-details}

\paragraph{Stage 1 Negative Screening.}
Few-shot black-box evolution exhibits high variance under a $200$-example inner dev set: only 1 of 4 recommendation rounds cleared zero against same-run $P_0$ ($\tstar$, $+10.78\pp$); follow-up deep search (\texttt{postnegative}, $26{,}412$ requests) saw depth-4 winner \texttt{shuffled\_display} drop $-2.02\pp$ at depth~6, and domain-balanced feedback selection degraded dev Hit@1 by $-4.01\pp$ ($[-7.80, -0.10]$).
Rather than discarding suboptimal evolved trials, Stage~1 retains all $K{=}22$ hash-deduplicated programs as a complementary teacher portfolio.

\paragraph{Compute and Reproducibility Fixes.}
Stage~2 and Stage~3 runs executed on H100, B200, and A100 GPUs with automatic preemption/resume from intermediate checkpoints.
Three low-level engineering fixes proved essential for \texttt{Qwen3.5-0.8B-Base} RL compatibility:
(1)~converting text-only SFT checkpoints back to native Qwen3.5 parameter layout for clean weight loading;
(2)~enforcing byte-identical chat-template tokenization between SFT and RL; and
(3)~supplying the missing \texttt{<|im\_end|>} EOS token on the base checkpoint.

\end{document}